\documentclass[conference]{IEEEtran}
\usepackage{times}

\usepackage{cite}
\usepackage{multicol}
\usepackage{amsmath}
\usepackage{amsfonts}
\usepackage{graphicx}
\usepackage{xcolor}
\usepackage{tikz}
\usetikzlibrary{arrows.meta}
\usepackage[bookmarks=true]{hyperref}
\usepackage{multirow}
\usepackage{booktabs}
\usepackage{comment}
\usepackage{siunitx}
\usepackage{xspace}
\usepackage[table]{xcolor}

\NewDocumentCommand{\todo}{o m}{\textcolor{red}{\textbf{TODO\IfNoValueTF{#1}{}{(#1)}:} #2}}

\newcommand{\boldpar}[1]{\noindent\textbf{#1.}\xspace}

\newcommand{\rg}[1]{{\scriptsize\textcolor{black!60}{#1}}}
\usepackage{fontawesome5}
\begin{document}

\newif\ifblind
\blindfalse

\title{WrenchVLA: Learning Direct Wrench Control from Motion Demonstrations}

\ifblind
\author{Author Names Omitted for Anonymous Review. Paper-ID 3898}
\else
\author{
  \IEEEauthorblockN{Yannik Blei, Reihaneh Mirjalili, Seongjin Bien,
    Michael Krawez, Lukas Rosenberger Schmid, and Wolfram Burgard}
  \IEEEauthorblockA{University of Technology Nuremberg  }
}
\fi

\maketitle

\begin{abstract}
Many manipulation tasks require precise control of contact forces and
torques. Most Vision-Language-Action (VLA) models, however, predict pose
trajectories and leave contact forces to the low-level controller rather than directly commanding end-effector wrenches.
As a consequence, demonstration data is recorded almost exclusively as pose trajectories, and the wrench-annotated data needed to train policies that directly command contact forces remains scarce. %
To overcome this gap, we present WrenchVLA, the first multi-task VLA that
uses an end-effector wrench as its sole action space, together with a novel scheme to train it using only readily available motion demonstrations, without recorded wrench commands. %
During training, a differentiable robot model predicts the motion
produced by a sequence of wrench commands, accounting for
measured or reconstructed interaction wrenches. 
Our dynamics loss compares the poses and velocities induced by the predicted wrench against the demonstration.
In preliminary experiments, we demonstrate that WrenchVLA is capable of accurately reproducing the requested wrench behavior on a pressing task in simulation, succeeds in almost all real-robot gear insertion trials, and still remains competitive in simulation benchmarks that require high positional accuracy despite using direct regression that reduces inference time by up to a factor of four.
\end{abstract}

\IEEEpeerreviewmaketitle

\section{Introduction}

Many manipulation tasks require controlling not only where a robot moves, but also how it interacts with the environment. Most current vision-language-action (VLA) policies predict position actions, leaving interaction forces to emerge indirectly from tracking errors and the low-level controller. Prior work addresses this limitation by conditioning motion on force or tactile feedback or through adaptive impedance controllers. Others use hybrid force-position control to specify force and motion targets ~\cite{yu2026forcevla,xue2025rdp,kim2026compvla,liu2025forcemimic}.
Direct wrench control takes a different approach: it commands end-effector forces and torques without a position target. However, its adoption has been limited by the scarcity of wrench-action demonstrations~\cite{hechtl2026wrenchact}.

Our \textbf{hypothesis} is that position-action demonstrations, together with a robot dynamics model, are sufficient for direct end-effector wrench control. We predict that such a policy will (i) match the performance of a position-action policy on free-space tasks and (ii) outperform it on tasks requiring specific contact forces.

We test this hypothesis by introducing \textit{WrenchVLA} with a novel dynamics loss that rolls out predicted wrench and reconstructed contact wrench sequences through a differentiable robot model and evaluates how well the resulting motion matches the demonstration. This enables training without specialized commanded-wrench demonstrations. Explicit interaction wrenches from a wrist mounted force-torque (F/T) sensor can also be incorporated when
available.

We propose two WrenchVLA architectures: an adapter that converts
the plan of a pretrained position-action VLA into wrench commands, and a
wrench-native policy that predicts wrench commands directly. 
We evaluate both on simulated and real-robot tasks, including general
manipulation and force-sensitive interactions.
Our \textbf{main contributions} are:

\begin{figure}[t]
    \centering
    \includegraphics[width=\linewidth]{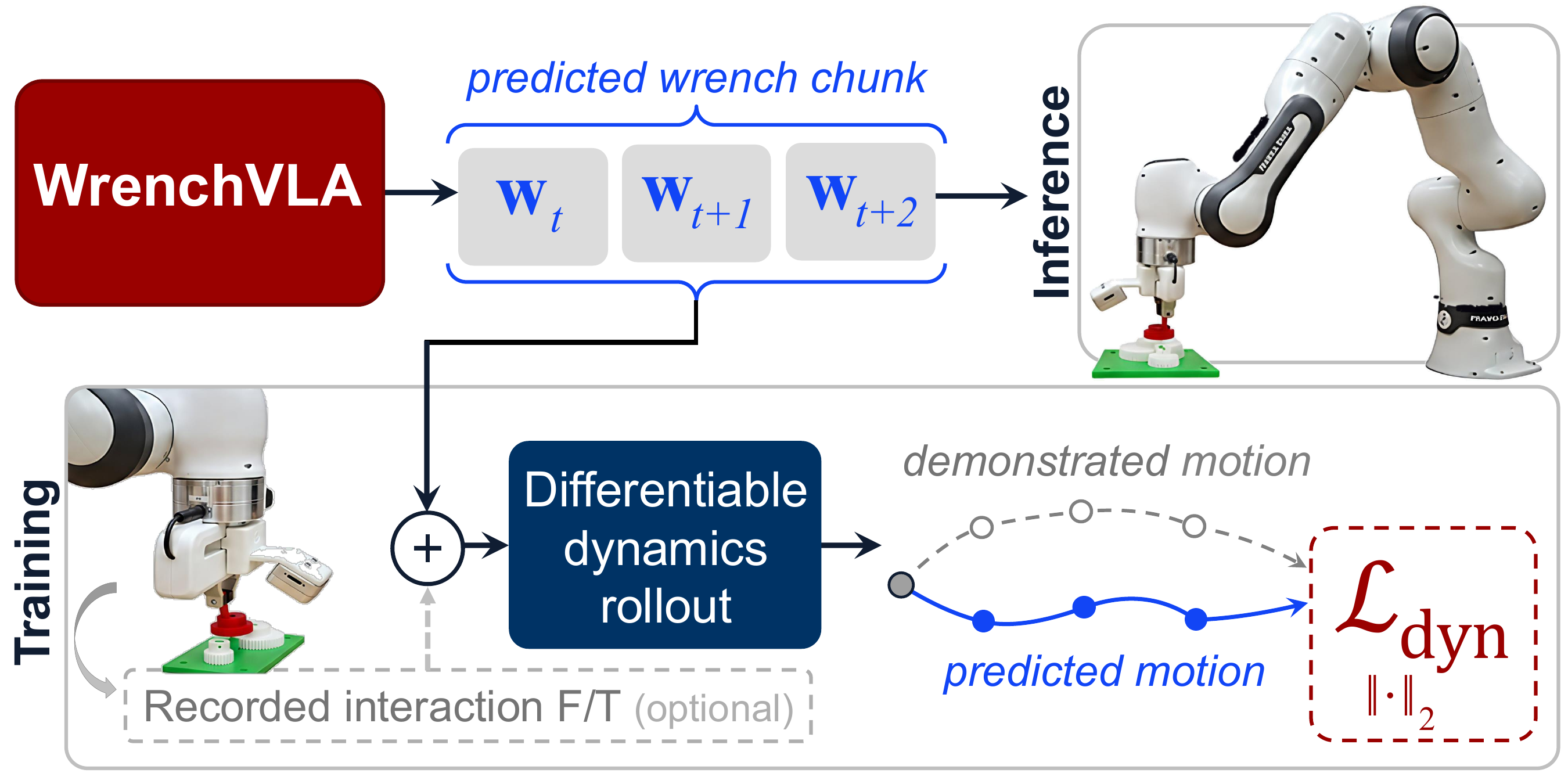}

    \caption{Overview of the WrenchVLA approach: Our method learns a wrench-action policy from traditional motion demonstrations alone using the proposed dynamics loss $\mathcal{L}_{\mathrm{dyn}}$. When available, it can additionally incorporate explicitly measured interaction forces and torques.}
    \label{fig:overview}
    
\end{figure}

\begin{itemize}
    \item A dynamics loss that evaluates predicted wrench actions through their effects on robot motion and a mechanism to extract contact wrench from state-action pairs.
    \item To the best of our knowledge, the first multi-task VLA that uses direct end-effector wrench control, demonstrated in two architectures (adapter and wrench-native). 
    \item A series of evaluations showing that WrenchVLA performs great on several manipulation tasks and outperforms baselines on force-sensitive contact-rich tasks by up to 62\%. 
\end{itemize}
We will open-source our implementation upon acceptance of our work.
\section{Related Work}
\label{sec:related}
Vision-language-action models (VLAs) translate visual observations and
language instructions into robot actions. RT-2~\cite{zitkovich2023rt2}
and OpenVLA~\cite{kim2024openvla} encode actions as discrete tokens,
while Octo~\cite{octo2024} and $\pi_0$~\cite{black2024pi0} generate
continuous action chunks using diffusion and flow matching, respectively. 
In contact-rich tasks such as peeling, reproducing the tool motion alone may be insufficient when success also depends on the applied force~\cite{liu2025forcemimic}. 
To tackle this issue, ForceVLA~\cite{yu2026forcevla} conditions
its action predictions on wrench feedback through a force-aware mixture
of experts, while Reactive Diffusion Policy~\cite{xue2025rdp} uses tactile feedback to adjust actions during chunk execution.
Based on impedance
control~\cite{hogan1985impedance}, CompVLA~\cite{kim2026compvla} predicts time-varying stiffness along each axis of a compliance frame and a virtual displacement that shifts the equilibrium pose.
ForceMimic~\cite{liu2025forcemimic} learns to predict the pose and
wrench trajectories of tools from force--motion demonstrations and switches
from position control to hybrid force--position control when the
predicted force magnitude exceeds a threshold for consecutive time steps. 
ForceVLA2~\cite{li2026forcevla2} conditions its predictions of
end-effector pose changes and target wrenches on real-time wrench measurements and subtask-specific force prompts. 
These methods use wrench or tactile data from demonstrations during training. 

Xie et al.~\cite{xie2025unfettered} and Wrench-ACT~\cite{hechtl2026wrenchact} command end-effector wrenches without arm position targets during forceful execution. Xie et al. prompt a vision-language model to specify a target end-effector wrench and its duration. Wrench-ACT, the closest prior work, learns a task-specific policy that predicts a 6D wrench and gripper opening from observations, however, using operator-commanded wrenches as training labels.

When demonstrations lack action labels, SOIL~\cite{radosavovic2021stateonly} jointly trains a policy and an inverse
dynamics model. The inverse model learns from the policy's own rollouts
and supplies predicted action labels for state-only demonstrations.   
Pham et al.~\cite{pham2017hand}
estimate fingertip forces from tracked motion using a recurrent network,
then refine the estimates through physics-based optimization. 
DexForce~\cite{chen2025dexforce} uses contact forces measured during kinesthetic demonstrations to compute the fingertip position targets that its policy learns to predict.
HOForce~\cite{wang2026hoforce} estimates fingertip contact forces for each
recorded interaction by matching simulated object trajectory to the motion
reconstructed from RGB-D video. In contrast, our method learns from motion demonstrations to directly command end-effector wrenches without operator-commanded wrench labels. A differentiable robot dynamics model combines the predicted commands with measured or reconstructed interaction wrenches, and we supervise the policy by comparing the resulting end-effector poses and velocities with those in the demonstration.

\section{Theory}
\label{sec:theory}

To train wrench-space policies on existing pose-based imitation learning datasets, we propose to supervise their actions through the motion they induce on the robot.
Given a robot dynamics model and optionally explicit information about external
interaction wrenches, we evaluate predicted wrench sequences by how
closely their resulting trajectories reproduce the demonstrated motion.

Pointwise wrench regression, \textit{i.e.,} training the model directly on the difference between predicted and labeled wrenches, does not explicitly account for how
action errors propagate through the robot dynamics. An early wrench
error changes subsequent velocities and can produce displacement
errors throughout an action chunk. We therefore introduce a
differentiable dynamics rollout that incorporates these accumulated
effects into the training objective.

\boldpar{From wrenches to motion}
For a point mass $m$ under a single external force $\mathbf w^{\mathrm{ext}}$,
Newton's second law gives
\begin{equation}
    m\mathbf a=\mathbf w^{\mathrm{ext}}.
\end{equation}

Similarly, consider robot translational dynamics with task-space
inertia $\Lambda_0=\Lambda\bigl(q(t_0)\bigr)$ at robot configuration $q$ held constant over the prediction horizon:
\begin{equation}
    \Lambda_0 \hat{\mathbf a}(t)
    =
    \hat{\mathbf w}(t)
    + \mathbf w^{\mathrm{ext}}(t)
    - D\hat{\mathbf v}(t),
\end{equation}
where $\hat{\mathbf a}$ is the predicted acceleration, $\hat{\mathbf{v}}$ is the end effector velocity,
$\hat{\mathbf w}$ and $\mathbf w^{\mathrm{ext}}$ are the force components
of the predicted and interaction wrenches, respectively,
and $D$ is the controller damping.
Here, $t\in[t_0,\,t_0+K\Delta t]$ denotes time within the prediction
horizon, which starts at $t_0$ and spans $K$ control steps of length
$\Delta t$.
With $\hat{\mathbf a}=\dot{\hat{\mathbf v}}$, this equation of motion is
a first-order, linear, inhomogeneous ordinary differential equation in
the velocity with constant coefficients. Starting from the demonstrated
velocity at the chunk start, it has the closed-form solution
(variation of constants) at any time $t_e$ within the horizon:
\begin{equation}
\begin{aligned}
    \hat{\mathbf v}(t_e)
    ={}& e^{-A(t_e-t_0)}\,\mathbf v(t_0) \\
    &+ \int_{t_0}^{t_e} e^{-A(t_e-t)}\,\Lambda_0^{-1}
    \Big(
        \hat{\mathbf w}(t)
        + \mathbf w^{\mathrm{ext}}(t)
    \Big)\,dt,
\end{aligned}
\label{eq:velocity_solution}
\end{equation}
with $A=\Lambda_0^{-1}D$. Integrating once more gives the displacement
relative to the chunk start:
\begin{equation}
    \hat{\mathbf x}(t_e)
    = \int_{t_0}^{t_e} \hat{\mathbf v}(t)\,dt.
\end{equation}

Thus, force errors affect velocity, and velocity errors accumulate
into displacement errors. During training, we apply this
solution once per control period to the full six-dimensional wrench
commands (Sec.~\ref{sec:dynamics_loss}).

\boldpar{Dynamics loss}
Let $\mathbf e_{x,j}$ and $\mathbf e_{v,j}$ denote the local pose
and velocity errors between the predicted and demonstrated states
at rollout step $j$. As a quadratic error function, we define
\begin{equation}
    V(\mathbf e_x,\mathbf e_v)
    =
    \mathbf e_x^\top Q_x \mathbf e_x
    +
    \mathbf e_v^\top Q_v \mathbf e_v,
    \qquad Q_x,Q_v \succ 0.
\end{equation}

The weighting matrices $Q_x$ and $Q_v$ determine the relative
penalties on translation, rotation, linear velocity, and angular
velocity errors. We choose diagonal matrices using positive
normalization scales $\mathbf s_x,\mathbf s_v \in \mathbb R_{>0}^{6}$:
\begin{align}
    Q_x &= \operatorname{diag}
    \left(s_{x,1}^{-2},\ldots,s_{x,6}^{-2}\right), \\
    Q_v &= \operatorname{diag}
    \left(s_{v,1}^{-2},\ldots,s_{v,6}^{-2}\right).
\end{align}

A smaller scale assigns a larger penalty to the corresponding error.
These scales make translational and rotational errors comparable
despite their different units. 
We evaluate this error function along the integrated trajectory and divide by the number of degrees of freedom, 6, in Cartesian space:
\begin{equation}
    \mathcal L_{\mathrm{dyn}}
    =
    \frac{1}{6K}
    \sum_{j=1}^{K}
    V(\mathbf e_{x,j},\mathbf e_{v,j}).
\label{eq:ldyn}
\end{equation}

Gradients propagate through the dynamics rollout to the predicted
wrench sequence. The resulting objective encourages actions that
reproduce both the demonstrated trajectory and its velocity profile under the external wrench,
penalizing action errors according to their consequences for motion.

\boldpar{Scope}
The rollout evaluates each action under the contact conditions of the demonstration: the external wrench and the model terms are taken from the demonstration and held fixed. It therefore does not predict how contact changes when the policy deviates, for example when it reaches a surface earlier or faster. The loss thus measures the consequences of wrench errors along the demonstrated motion.

\section{Method}
\label{sec:method}

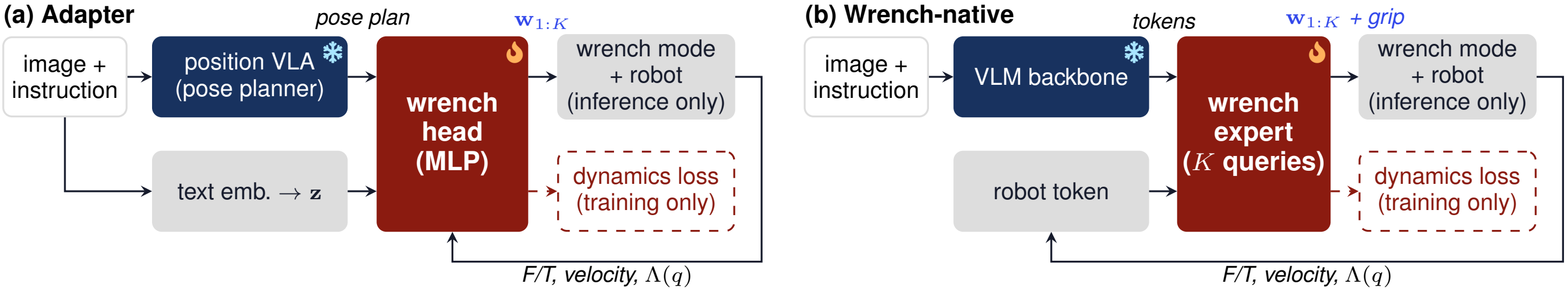
\begin{figure*}[t]
    \centering
    \definecolor{archNavy}{HTML}{18325F}
\definecolor{archRed}{HTML}{8B1B10}
\definecolor{archBlue}{HTML}{3147EB}
\definecolor{archGray}{HTML}{DDDDDD}
\definecolor{archInk}{HTML}{161B2C}
\definecolor{archIce}{HTML}{A8E4FF}
\definecolor{archFlame}{HTML}{FFB15C}

\resizebox{\linewidth}{!}{%
\begin{tikzpicture}[
    x=1mm, y=1mm, font=\sffamily\fontsize{7.5}{8.5}\selectfont,
    block/.style={draw, rounded corners=1mm, line width=.6pt, align=center,
                  inner sep=1.5pt, minimum height=9mm},
    pretrained/.style={block, draw=archNavy, fill=archNavy, text=white, minimum width=22mm},
    trained/.style={block, draw=archRed, fill=archRed, text=white},
    feature/.style={block, draw=archGray, fill=archGray, text=archInk, minimum width=22mm},
    expert/.style={trained, minimum width=17mm, minimum height=22mm,
                   font=\sffamily\fontsize{8.5}{9.5}\selectfont\bfseries},
    training only/.style={draw=archRed, dashed},
    flow/.style={->, >=stealth, draw=archInk, line width=.6pt},
    heading/.style={anchor=south west, inner sep=0pt, font=\sffamily\footnotesize\bfseries},
    annotation/.style={inner sep=1pt, font=\sffamily\scriptsize\itshape}
]
    \foreach \panel/\offset in {1/0,2/91} {
        \begin{scope}[xshift=\offset mm]
            \node[block, draw=archGray, minimum width=14mm] (input) at (7,0)
                {image +\\instruction};
            \node[block, draw=archGray, fill=archGray, text=archInk, minimum width=20mm]
                (robot) at (73,0) {wrench mode\\+ robot\\(inference only)};
            \node[block, training only, fill=white, text=archRed, minimum width=20mm]
                (loss) at (73,-13) {dynamics loss\\(training only)};
            \ifnum\panel=1\relax
                \node[heading] at (0,5.5) {(a) Adapter};
                \node[pretrained] (encoder) at (28,0) {position VLA\\(pose planner)};
                \node[feature] (aux) at (28,-13) {text emb.\ $\to \mathbf{z}$};
                \node[expert] (head) at (51,-6.5) {wrench\\head\\(MLP)};
                \def\encoderoutput{pose plan}
                \def\commandoutput{$\mathbf{w}_{1:K}$}
                \draw[flow] (input.south) |- (aux.west);
                \coordinate (feedback) at (head.south);
            \else
                \node[heading] at (0,5.5) {(b) Wrench-native};
                \node[pretrained] (encoder) at (28,0) {VLM backbone};
                \node[feature] (aux) at (28,-13) {robot token};
                \node[expert] (head) at (51,-6.5) {wrench\\expert\\($K$ queries)};
                \def\encoderoutput{tokens}
                \def\commandoutput{$\mathbf{w}_{1:K}$ + grip}
                \coordinate (feedback) at (aux.south);
            \fi

            \node[anchor=north east, inner sep=1.5pt, text=archIce, font=\scriptsize]
    at (encoder.north east) {\faSnowflake};
\node[anchor=north east, inner sep=1.5pt, text=archFlame, font=\scriptsize]
    at (head.north east) {\faFire};
            \draw[flow] (input.east) -- (encoder.west);
            \draw[flow] (encoder.east) -- node[annotation, above=5mm] {\encoderoutput}
                (head.west |- encoder.east);
            \draw[flow] (aux.east) -- (head.west |- aux.east);
            \draw[flow] (head.east |- robot.west) --
                node[annotation, above=5mm, text=archBlue] {\commandoutput} (robot.west);
            \draw[flow, training only] (head.east |- loss.west) -- (loss.west);
            \coordinate (return row) at (0,-21);
            \draw[flow] (robot.east) -- ++(3,0)
                |- node[pos=.75, annotation, below] {F/T, velocity, $\Lambda(q)$}
                (feedback |- return row) -- (feedback);
        \end{scope}
    }
\end{tikzpicture}%
}%
%
    \caption{WrenchVLA architectures. (a) Adapter: a pretrained position-action VLA provides a pose plan; a learned
    wrench head converts it, together with a language latent $\mathbf z$ and the measured force/torque, end-effector
    velocity, and task-space inertia $\Lambda(q)$, into a chunk of $K$ wrench commands. (b) Wrench-native: the VLA's
    action expert is repurposed as a wrench expert. From a robot token, which encodes the same measurements, and $K$
    learned query tokens, it outputs wrench and gripper commands directly, without a pose plan. The \textcolor[HTML]{18325F}{\textbf{blue}} color indicates
    frozen and \textcolor[HTML]{8B1B10}{\textbf{red}} stands for trained/fine-tuned. 
    }
    \label{fig:arch}
\end{figure*}

WrenchVLA predicts chunks of end-effector wrench commands.
During training, we evaluate these commands through the
differentiable dynamics rollout introduced in section \ref{sec:theory}.
This section specifies the inference details, the quantities
computed from demonstrations, the training objective, and the policy
architectures.

\boldpar{Wrench Command Execution}
The task-space action is a wrench
$\mathbf w \in \mathbb R^6$, comprising force and torque.
The robot executes this command through
\begin{equation}
\begin{split}
    \boldsymbol\tau
    ={}&
    J(q)^\top \bigl(\mathbf w-D\mathbf v\bigr)
    + \boldsymbol\tau_{\mathrm{bias}}(q,\dot q) \\
    &+ N(q)^\top\boldsymbol\tau_{\mathrm{null}},
\end{split}
\label{eq:wrench_mode}
\end{equation}
where $q$ and $\dot q$ are the joint positions and velocities,
$J(q)$ is the end-effector Jacobian, and
$\mathbf v=J(q)\dot q$ is the end-effector velocity (linear and angular).
The fixed damping matrix is
\begin{equation}
    D =
    \begin{bmatrix}
        d_{\mathrm{lin}}I_3 & 0 \\
        0 & d_{\mathrm{rot}}I_3
    \end{bmatrix}.
\end{equation}

The bias term $\boldsymbol\tau_{\mathrm{bias}}$ compensates gravity and Coriolis effects.
The final term applies null-space control through the
dynamically consistent null-space projector $N(q)$.
The task-space controller contains damping but no position
setpoint or stiffness term. The command is held constant over
each control period $\Delta t$.

\boldpar{Demonstration Preprocessing}
For each demonstration step $i$, we use joint states
$(q_i,\dot q_i)$, end-effector poses $(p_i,R_i)$, and velocities
$\mathbf v_i$. We estimate joint accelerations by finite differences.
All task-space quantities use a common reference frame.
The motion-equivalent wrench is:
\begin{equation}
\mathbf w_i^{\mathrm{mot}}   =
    \bar J(q_i)^\top
    \Bigl(
        \boldsymbol\tau_{\mathrm{ID}}
        (q_i,\dot q_i,\ddot q_i)
        -
        \boldsymbol\tau_{\mathrm{bias}}(q_i,\dot q_i)
    \Bigr)
    + D\mathbf v_i,
\label{eq:wmot}
\end{equation}
where $\bar J$ is the dynamically consistent inverse of the
Jacobian~\cite{khatib1987unified} and $\boldsymbol\tau_{\mathrm{ID}}$ is contact-free inverse
dynamics, including passive joint torques. Let
$\mathbf w_i^{\mathrm{ext}}$ denote the wrench exerted by the
environment on the robot. The wrench regression label is
the sum of motion-equivalent wrench and the external wrench (minus due to convention):
\begin{equation}
    \mathbf w_i^\star
    =
    \mathbf w_i^{\mathrm{mot}}
    -
    \mathbf w_i^{\mathrm{ext}}.
\label{eq:reproducing_wrench}
\end{equation}

The source of $\mathbf w_i^{\mathrm{ext}}$ depends on the data.
When a wrist force/torque sensor or an
external-wrench estimate from joint torque sensors is available, we
use it directly, expressed in the task-space frame.
If the demonstration controller is known, we reconstruct
the external wrench as the difference between the net wrench that the
observed motion requires and the wrench
$\mathbf w_i^{\mathrm{ctrl}}$ the controller applied:
\begin{equation}
    \mathbf w_i^{\mathrm{ext}}
    = \bigl(\mathbf w_i^{\mathrm{mot}} - D\mathbf v_i\bigr)
    - \mathbf w_i^{\mathrm{ctrl}}.
\label{eq:wext_ctrl}
\end{equation}
The controller wrench is:
\begin{equation}
    \mathbf w_i^{\mathrm{ctrl}} =
    \begin{cases}
        \Lambda(q_i)\bigl(K_p\mathbf e_i - K_d\mathbf v_i\bigr)
            & \text{task-space control,} \\[2pt]
        \bar J(q_i)^\top \boldsymbol\tau_i^{\mathrm{ctrl}}
            & \text{joint-space control,}
    \end{cases}
\end{equation}
with gains $K_p,K_d$, pose error $\mathbf e_i$ to the commanded
target, and applied joint torque $\boldsymbol\tau_i^{\mathrm{ctrl}}$,
which is recorded or reconstructed from the controller law, such as a
joint PD law.
If the controller parameters are unknown, they could be identified
from contact-free segments, where
$\mathbf w_i^{\mathrm{ext}}=\mathbf 0$ and the controller wrench
follows from the observed motion alone. We leave this to future work.

\subsection{Training Objective}
\label{sec:dynamics_loss}

\boldpar{Rollout}
For a chunk starting at demonstration step $k$ with $K$ wrench commands,
predicted by default in a single forward pass without flow matching, we apply the velocity solution of
Eq.~\eqref{eq:velocity_solution} once per control period $\Delta t$, with the
wrench and the task-space inertia $\Lambda(q_{k+j})$ held constant
within the period, in all six dimensions. Two model terms computed
from the recorded states are added to the external wrench and the
velocity update, respectively: the passive joint torques, such as
joint damping, projected to task space; and the velocity change caused
by the configuration-dependent Jacobian. Translation is advanced with the velocity at the start of each period
(forward Euler). For orientation, we sum the angular velocity into a
rotation vector %
which is accurate when the rotation axis changes little within a chunk. This
yields the rollout states $\hat{\mathbf v}_j$ and
$\hat{\mathbf x}_j$ for $j=[1,\dots,K]$, starting from
$\hat{\mathbf v}_0=\mathbf v_k$ and $\hat{\mathbf x}_0=\mathbf 0$.

\boldpar{Losses}
We compare the rollout with the demonstration. With the ground truth
displacement relative to the chunk start
\begin{equation}
    \mathbf x_{k,j}
    =
    \begin{bmatrix}
        p_{k+j}-p_k \\
        \operatorname{rotvec}
        \bigl(R_{k+j}R_k^\top\bigr)
    \end{bmatrix},
\end{equation}
the tracking errors are
$\mathbf e_{x,j}=\hat{\mathbf x}_j-\mathbf x_{k,j}$ and
$\mathbf e_{v,j}=\hat{\mathbf v}_j-\mathbf v_{k+j}$, on which the
dynamics loss $\mathcal L_{\mathrm{dyn}}$ of Eq.~\eqref{eq:ldyn} is
evaluated. We optionally anchor predictions to the wrench labels of
Eq.~\eqref{eq:reproducing_wrench}: 
\begin{equation}
    \mathcal L_w = \frac{1}{6K}\sum_{j=0}^{K-1}
    \mathbf e_{w,j}^\top Q_w \mathbf e_{w,j}.
\end{equation}
with
$\mathbf e_{w,j}=\hat{\mathbf w}_{k+j}-\mathbf w^\star_{k+j}$ and
$Q_w=\operatorname{diag}(s_{w,1}^{-2},\ldots,s_{w,6}^{-2})$.
The complete objective is thus
$\mathcal L=\mathcal L_{\mathrm{dyn}}+\lambda_w\mathcal L_w$,
with $\lambda_w=1$ unless stated otherwise. Setting $\lambda_w=0$ removes the direct wrench-label
loss. The wrench-native
architecture also uses a binary cross-entropy loss for the gripper.

\boldpar{Combination with flow matching}
The dynamics loss can also be added to a flow-matching action expert
that generates the wrench chunk. Let $\mathbf A_t$ be the noised label
chunk at flow time $t$ and $\mathbf u_\theta$ the predicted velocity
field. We apply the objective above to the one-step estimate
$\hat{\mathbf A}=\mathbf A_t-t\,\mathbf u_\theta(\mathbf A_t,t)$ of the
clean chunk:
\begin{equation}
    \mathcal L_{\mathrm{fm+dyn}}
    =
    \mathcal L_{\mathrm{fm}}
    +\lambda_{\mathrm{dyn}}\,(1-t)^2
    \bigl(\mathcal L_{\mathrm{dyn}}+\lambda_w\mathcal L_w\bigr)
    \big|_{\hat{\mathbf A}},
\end{equation}
where $\mathcal L_{\mathrm{fm}}$ is the usual flow-matching loss and
$(1-t)^2$ down-weights samples at high noise. We use
$\lambda_{\mathrm{dyn}}=10^{-3}$. 

\subsection{Architectures}

We consider two architectures for WrenchVLA (Fig.~\ref{fig:arch}).

\boldpar{Modular approach (adapter)}
The adapter retains a pretrained position-action VLA as a pose
planner. It predicts 50 relative world-frame pose transformations
and gripper commands every four control steps. The poses form a
reference trajectory. The wrench head predicts a $K\times6$ command
chunk from reference poses at horizons $\{1,2,3,5,10\}$, end-effector
velocities and force/torque histories at $\{0,1,2,3,5\}$ steps,
the task-space inertia $\Lambda(q)$, and a language
vector $\mathbf z$. A multilayer perceptron (MLP) with two hidden layers of width 512 maps the instruction embedding of the VLA to the
12-dimensional vector $\mathbf z$. We train this MLP jointly with
the wrench head, which has three 256-unit hidden layers. The head
uses $\mathbf z$ to adapt its commands to the instruction, for
example to distinguish a gentle press from a hard one.

\boldpar{Wrench-native approach}
The wrench-native architecture keeps the VLA's vision-language
backbone frozen and repurposes its action expert. 
The expert's transformer layers and their attention to the vision-language tokens are fine-tuned, but its inputs and outputs change: the noisy
action tokens are replaced by a robot token and $K$ learned query
tokens, one per step of the wrench chunk. The expert processes all tokens and outputs a wrench and gripper command at each query
token. The
robot token encodes the end-effector velocity, force/torque
histories and $\Lambda(q)$. By default the expert is trained with the
dynamics loss alone and predicts the chunk in a single forward pass without relying on flow matching
(Sec.~\ref{sec:dynamics_loss}). 
The gripper uses a binary cross-entropy loss. 

\section{Preliminary Experiments}
Our experiments address three questions. First, do wrench actions match
position actions on tasks that mainly require positional accuracy
(\textbf{hypothesis~(i)})? Second, do they improve performance in contact-rich tasks (\textbf{hypothesis~(ii)})? Third, how much does the dynamics loss
contribute?

\begin{table}[t]
\centering
\caption{Success rates in \%. For Variant A we report the average of three wrench-head seeds. Gear Insertion uses 20 rollouts per policy. Bold: best per backbone and task.}

\setlength{\tabcolsep}{5pt}
\begin{tabular}{@{}c l cccc@{}}
\toprule
& & \multicolumn{3}{c}{Simulation} & Real \\
\cmidrule(r){3-5}\cmidrule(l){6-6}
\multicolumn{2}{l}{Method} & LIBERO & \shortstack{Press Plate}
  & \shortstack{Faucet Turn} & \shortstack{Gear Insrt.} \\
\midrule
\multirow{3}{*}{\rotatebox[origin=c]{90}{$\pi_{0.5}$}}
& Original (position) & \textbf{97.0} & 34.2 & 9.5 & 85.0 \\
& WrenchVLA-A & 90.8 & 56.9 & \textbf{23.3} & 65.0 \\
& WrenchVLA-N & 90.5 & \textbf{96.7} & 22.0 & \textbf{90.0} \\
\arrayrulecolor{gray!30}
\midrule
\arrayrulecolor{black}
\multirow{3}{*}{\rotatebox[origin=c]{90}{\scriptsize\textit{SmolVLA}}}
& Original (position) & \textbf{64.1*} & 62.5 & 37.0 & 90.0 \\
& WrenchVLA-A & 60.9 & 87.8 & 46.3 & 90.0 \\
& WrenchVLA-N & \textbf{64.1} & \textbf{99.2} & \textbf{62.5} & \textbf{100} \\
\bottomrule
\end{tabular}

{\footnotesize *Results obtained from the public checkpoint of~\cite{shukor2025smolvla}, since our method extends that checkpoint. Numbers differ from the ones reported in~\cite{shukor2025smolvla}.}
\label{tab:results}

\end{table}

\subsection{Experimental Setup}
\boldpar{Backbones}
We evaluate both our architectures across different backbones, specifically SmolVLA~\cite{shukor2025smolvla} and $\pi_{0.5}$~\cite{intelligence2025pi05}.

\boldpar{Tasks}
We evaluate WrenchVLA on position-dominant and force-sensitive simulation tasks. Position-dominant tasks use LIBERO~\cite{liu2023libero}, which primarily requires positional accuracy (2000 rollouts per policy across 40 tasks). 
 We consider two force-sensitive tasks: First, the newly introduced \emph{Press Plate} task, where the robot vertically presses down on a horizontal plane with target forces of \SI{30}{\newton}, \SI{15}{\newton}, and \SI{5}{\newton}, labeled as ``hard,'' ``soft,'' and ``gently''. A trial succeeds if the settled force is within 20\% of the target.
Second, \emph{Faucet Turn} (ForceBench \cite{han2026forcebench}), which requires turning a kitchen faucet past a randomly placed resistance peak (200 scripted demonstrations). We also evaluate ManiFeel's \emph{Gear Insertion} \cite{luu2026manifeel} on a real Franka FR3 with 3D-printed gears, collecting 200 expert demonstrations with small randomizations on initial end-effector and gear grasp positions. All demonstrations include robot proprioception, third-person and wrist camera observations, and actions.

\boldpar{Training} We set the damping to $60$\,N\,s/m for translation and $3$\,N\,m\,s/rad
for rotation and precompute the dynamics terms with
MuJoCo~\cite{todorov2012mujoco}. For the adapter (WrenchVLA-A), we fine-tune the base VLA
on relative end-effector pose actions for $10$k--$25$k steps, freeze it,
and train one wrench head per benchmark ($K=8$, $20$k steps, AdamW, batch
size $1024$, learning rate $10^{-3}$). During head training, we re-anchor
the reference every four control steps, perturb it with small offsets and
timing jitter at contact onset, and scale each sample's force/torque
history by a random gain in $[0.2,5]$.
The native model (WrenchVLA-N) predicts chunks of
$K=24$ steps. It trains for $50$k steps on LIBERO and continues from this
checkpoint for $10$k--$25$k steps on the other tasks (AdamW, batch size $64$,
learning rate $10^{-4}$).
All WrenchVLA results in Table~\ref{tab:results} predict wrenches by regression without flow matching, while the position-action baselines use their native flow-matching action experts.

\subsection{Results}

Table~\ref{tab:results} compares the success rates of WrenchVLA-A and WrenchVLA-N with their respective position-action baselines. We conduct 500 rollouts per LIBERO task suite, 120 on \emph{Press Plate}, and 200 on \emph{Faucet Turn}. For real gear insertion, we conduct 20 trials per condition.

\boldpar{Position-dominant tasks} 
On LIBERO, both WrenchVLA variants trail the $\pi_{0.5}$ baseline by roughly 6\%, while with SmolVLA, WrenchVLA-N matches the baseline and WrenchVLA-A trails by only 3 points. Per-task analysis reveals two failure modes: (i) tasks requiring millimeter-level accuracy (e.g., grasping a bottle by its neck), where small wrench prediction errors accumulate, and (ii) grasps far from the object's center of gravity, where rapid changes in $w_{ext}$ during lifting exacerbate wrench prediction errors.

\boldpar{Force-sensitive tasks} WrenchVLA's gains on force-sensitive tasks outweigh its position-dominant performance losses. On \emph{Press Plate}, WrenchVLA-N improves success rates by \textbf{62.5\%} and \textbf{36.7\%} over the $\pi_{0.5}$ and SmolVLA baselines, respectively, with WrenchVLA-A achieving smaller but substantial gains. While baselines both under- and over-exert force, WrenchVLA grounds language commands about strength (``hard,'' ``soft,'' ``gently'') in distinct target forces. In failure cases, WrenchVLA-A primarily overshoots the target. WrenchVLA-N performs most reliably, indicating that a wrench action space is better suited for such tasks.
\emph{Faucet Turn} requires precise grasping and force adaptation to overcome the resistance peak. Both WrenchVLA variants primarily fail at grasping but reliably turn the faucet once contact is established. This advantage is less pronounced with $\pi_{0.5}$ due to its lower positional accuracy on this task.

\boldpar{Real gear insertion} WrenchVLA-N performs on par with position-action baselines, achieving 100\% and 90.0\% with SmolVLA and $\pi_{0.5}$, respectively, versus 90.0\% and 85.0\% for the baselines. These differences are not statistically significant (20 rollouts per policy). The strategies differ, however:
WrenchVLA-N slides the gear over the peg while pressing down, whereas the
baselines appear to align it visually first.
WrenchVLA-A reaches 90.0\% with SmolVLA but only 65.0\% with
$\pi_{0.5}$, where it often stops mid-insertion.

\boldpar{Sensitivity to random seed} WrenchVLA-A exhibits substantial seed sensitivity to scripted demonstrations on simulation tasks, with success rates ranging from 1.0\% to 83.5\% on \emph{Faucet Turn} with SmolVLA and from 42.5\% to 80.8\% on \emph{Press Plate} with $\pi_{0.5}$. In contrast, variation on LIBERO remains within 2.6\%. This suggests two convergence modes: the wrench head either follows the plan or learns to reproduce demonstrated motions from its remaining inputs when inputs and outputs are correlated in the data. Preliminary experiments introducing \SI{5}{\milli\meter} variations in demonstrated approach paths eliminated seed sensitivity on \emph{Faucet Turn} with SmolVLA, but not with $\pi_{0.5}$ or on \emph{Press Plate}.
We did not observe such behavior for WrenchVLA-N.

\begin{table}[t]
\centering
\caption{Ablation of the dynamics loss on LIBERO (WrenchVLA-N, $\pi_{0.5}$). Success rates in \%; inference time per forward pass on an NVIDIA H100 beside the prediction form. Bold: best.}
\label{tab:ablation}

\setlength{\tabcolsep}{5pt}
\begin{tabular}{@{}l cc@{}}
\toprule
Dynamics loss & Regression~\rg{(\SI{52}{ms})} & Flow matching~\rg{(\SI{215}{ms})} \\
\midrule
Without & 83.2 & 88.0 \\
With    & 90.5 & \textbf{92.1} \\
\bottomrule
\end{tabular}
\end{table}

To assess the contribution of the dynamics loss, we train WrenchVLA-N with $\pi_{0.5}$ on LIBERO with and without the loss and with regression or a flow matching objective while retaining the head architecture. In the process, we keep inputs, labels, training budget and action space fixed (Table~\ref{tab:ablation}). The dynamics loss substantially improves performance under both training objectives. Notably, regression with dynamics loss outperforms flow matching without it while offering substantially faster inference, suggesting that the dynamics loss can compensate for its reduced expressivity by imposing physically informed constraints on wrench predictions.

\section{Conclusion}
In this paper, we present  \textbf{WrenchVLA}, which, to the best of our knowledge, is the \textbf{first multi-task VLA that controls a robot entirely through end-effector wrench commands}. It learns the direct wrench control from conventional motion demonstrations without requiring recorded wrench commands.
Our novel dynamics loss provides physically grounded supervision while accounting for contact interactions. We propose two variants: The lightweight adapter extends existing VLAs with force-aware capabilities, while the native variant achieves stronger performance at a higher training cost. Preliminary results show substantial improvements in force-sensitive manipulation and competitive performance on position-dominant tasks. These results support our hypothesis that VLA policies can learn wrench actions from position-action demonstrations, suggesting a path to training on large open-source datasets.

\ifblind
\boldpar{Plans to further validate our hypothesis}
Our next steps will focus on validating our hypothesis more broadly. We plan to investigate the generalization and scalability of wrench-action learning across more embodiments and contact-rich tasks. In this setting, we will pretrain WrenchVLA-N on large-scale motion datasets and fine-tune with force measurements. We will then test whether the force regulation learned during fine-tuning transfers to tasks seen only in pretraining, and to other robot embodiments. We will further investigate the causes of seed sensitivity in the Adapter approach and systematic ways to mitigate it, alongside exploring the scalability and architectural design of wrench-native VLAs.
\fi

\section*{Acknowledgment}
This work was partially supported by the German Federal Ministry of Research, Technology and Space (BMFTR) under the Robotics Institute Germany (RIG).

\clearpage

\bibliographystyle{IEEEtran}
\bibliography{references}

\end{document}